\documentclass{article}

\usepackage[dblblindworkshop, final]{neurips_2026}

\usepackage[utf8]{inputenc} 
\usepackage[T1]{fontenc}    
\usepackage{hyperref}       
\usepackage{url}            
\usepackage{booktabs}       
\usepackage{amsfonts}       
\usepackage{nicefrac}       
\usepackage{microtype}      
\usepackage{xcolor}         

\usepackage{amsmath}        
\usepackage{graphicx}       
\usepackage{subcaption}     
\usepackage{float}          
\usepackage{placeins}       

\graphicspath{{figures/}}

\newcommand{\op}{\ensuremath{\mathit{op}}}
\newcommand{\prob}[3]{\ensuremath{#1\ \op\ #2 = #3}}

\title{Reflections of Human Mathematical Cognition in NLP Corpora and Large Language Models}
\workshoptitle{Developmental Perspectives on AI}

\author{%
  Ke Wei Zhang$^{1,2}$ \quad Varshini Chinta$^{3}$ \quad Sashank Varma$^{1}$ \\
  $^{1}$Georgia Institute of Technology, Atlanta, GA, USA \\
  $^{2}$Institute for Advanced Intelligence and Computation (IAIC), A*STAR, Singapore \\
  $^{3}$InfiniaML, Austin, TX, USA \\
  \texttt{\{keane,varma\}@gatech.edu}, \texttt{varshini.chinta@gmail.com}
}

\begin{document}

\maketitle

\begin{abstract}
We investigate the proposal that mathematical concepts are largely learned through experience in the symbolic environment. This proposal has previously been investigated using relatively small corpora. Here we use the Pile, an NLP corpus of 800GB. We explore its statistical structure and the correlation between this structure and the mathematical performance of the Pythia family of models trained on this corpus. We first find that frequency of numbers and arithmetic problems is a power function of their size, the same function that has been documented in cognitive science studies.
We next look for more direct evidence that this statistical structure impacts what is learned, finding that Pythia-12B-deduped's performance on mathematical tasks mirrors this power function and thus also matches human performance.
Finally, we show that the internal representation of numbers and arithmetic problems in Pythia-12B-deduped is similar to the compressed mental number line and memory fact network documented for humans. Our findings support the proposal that numerical and arithmetic abilities and their representations can be learned from the statistics of the symbolic environment. This study illustrates the potential of large NLP corpora for studies of mathematical cognition.
\end{abstract}

\section{Introduction}

Cognitive scientists have investigated how humans understand numbers and solve arithmetic problems \citep{ashcraft1992}.
Their studies have revealed empirical regularities that have led in turn to theories of the underlying mental representations. Some researchers propose that these representations are part of core knowledge \citep{spelke2007}.
Others emphasize the learning capacity of the mind and brain and argue that number and arithmetic abilities are acquired largely through experience in the symbolic environment and thus reflect its statistical structure \citep{piantadosi2012}.

The current study 
evaluates the second, learning proposal using the Pile \citep{gao2020pile}, an 800GB corpus for training LLMs, as a proxy for the symbolic environment. This is larger than the small corpora and manually compiled frequency tables used in classic cognitive science studies of mathematical cognition \citep{dehaene1992crosslinguistic}, \citep{hamann1986}. A recent study \citep{pajot2025} used the large Google Books Ngrams corpus (500B words). However, because the Pile is actually used for training LLMs, the impact of its statistical structure on model performance can be traced.

This study documents the statistical distribution of numbers and arithmetic problems in the Pile and evaluates the correspondence to important regularities in human numerical and arithmetic cognition. It also asks whether LLMs trained on the Pile, when prompted on the same tasks given to human participants, show the same effects in their performance.
Finally, it probes the latent representations of LLMs, looking for evidence of the compressed mental number line and the memory fact network that has been documented for humans.

\subsection{Arithmetic performance of LLMs}

Although LLMs can now perform basic arithmetic relatively well even without calling external tools like calculators, significant barriers remain.
\citet{yan2025} show that while frontier models achieve 73.8\% to 99.8\% numeric accuracy on ordinary two-integer addition, their accuracy collapses to less than 7.5\% when numerical digits are replaced with novel symbols.
Even today's state-of-the-art models can make simple arithmetic errors: when Gemini 3 Flash was asked in April 2026 ``What is $3 \times 30 \times 300 \times 3000 \times 30000$?'' (with the instruction to avoid using external tools like Python or calculators), its answer of ``243,000,000,000 (or 243 billion)'' was off by an order of magnitude.

Recent work has shown that LLM arithmetic relies on special-case heuristics such as digit-level lookup, one-digit lookahead, and modular sub-circuits for individual digit positions \citep{baeumel2025lookahead,baeumel2025modular,nikankin2024} rather than general algorithms like the standard column-wise procedures for multi-digit numbers taught in schools and used by humans \citep{fuson1997children}.

Relevant to the learning proposal, the pretraining distribution also affects the arithmetic performance of LLMs. \citet{razeghi2022} demonstrated that models are up to 70\% more accurate on arithmetic problems whose operands appear frequently in the Pile and showed that this performance gap persists even after removing likely-memorized instances. This raises the question of whether these models are learning generalizable procedures or relying on statistical patterns in their pretraining data.

\subsection{Cognitive science studies}

The current study evaluates the proposal that number and arithmetic representations are
largely learned from experience in the symbolic environment, and thus reflect its statistical structure. What might this structure be? Cognitive science studies tell us what to look for.


\textbf{Number.} Numbers in the symbolic environment follow a known distribution, with the frequency of a number $x$ decreasing as a power function of its size $|x|$ \citep{dehaene1992crosslinguistic,pajot2025}.
Furthermore, there are sensible exceptions to this pattern: `culturally significant' numbers that occur more frequently than predicted by the power function. Examples include powers of 10 and their multiples stemming from our adoption of a base-10 number system \citep{landy2017}. Others follow from the denominations of currency notes, such as 5 and 25 \citep{pollmann1996}, and still others have historical origins such as 12 (``a dozen'', months of the year, inches in a foot).

This statistical distribution of numbers in the symbolic environment is reflected in the mental representation of numbers in people's heads. The number production task asks people to produce random numbers in a given range (e.g., 1--100). The probability that a number is produced decreases as a power function of its size, and culturally significant numbers are produced more frequently than this function predicts \citep{noma1975}, mirroring their increased frequency in the symbolic environment. This power function suggests that people represent numbers on a mental number line that is compressed, with smaller numbers more differentiable than larger numbers \citep{stevens1957}.


\textbf{Arithmetic.} Cognitive scientists have also investigated how people solve arithmetic problems of the form \prob{x}{y}{c}. The fundamental finding is the `problem size' effect: the `larger' the problem, the slower and more errorful people are \citep{groen1972,zbrodoff2005}. This effect holds for all four arithmetic operations \citep{ashcraft1992}. The `size' of a problem is typically measured by the size of the result $|c|$ or by the product of the operands $|x||y|$ (for all operations, not just multiplication) \citep{miller1984}. Another finding is the `operation effect': addition is easier than multiplication, which is easier than division \citep{campbell2001}.

Cognitive scientists have advanced models of the problem size effect \citep{ashcraft1992,siegler1988}.
The learning proposal is that the problem size effect simply reflects the distribution of arithmetic problems that people solve in the real world.
Evidence for this proposal comes from `textbook studies' that tabulate the frequency of different arithmetic problems across the textbooks of a curriculum \citep[e.g.,][]{hamann1986}. These studies find that the time to solve an arithmetic problem (i.e., retrieve the relevant arithmetic fact) decreases with its frequency in the (textbook) environment. They suggest that the problem size effect is not a function of problem size but rather of problem frequency, with larger problems being less frequent. A limitation of textbook studies is that textbooks do not represent the distribution of arithmetic problems in the overall symbolic environment; here, large NLP corpora are more comprehensive proxies.


\subsection{Research questions}

Cognitive science research on number and arithmetic understanding has revealed a number of effects that signal the nature of the underlying mental representations. Here, we ask whether these effects---and ultimately, these mental representations---can be understood as reflections of the statistical structure of the symbolic environment using the Pile, a very large NLP corpus \citep{gao2020pile}, and the Pythia family of models trained on it \citep{biderman2023pythia}.

\begin{enumerate}
\item Are numbers in the Pile distributed as a power function of their size, with exceptions for those that are culturally significant?
\item Are arithmetic problems in the Pile also distributed as a power function of their size? Are there exceptions for problems with numbers that are powers of 10 and their multiples given their outsize importance in the algorithms for multidigit arithmetic?
\item Does the distribution of numbers in the symbolic environment matter for performance? Specifically, do Pythia models trained on the Pile produce numbers according to a power function, again with exceptions for culturally significant numbers, matching human performance on the number production task?
\item And for arithmetic problems: are Pythia models more accurate on problems that occur more frequently in the Pile, and does this explain the problem size effect documented for humans?
\item Do Pythia models show evidence of a compressed number line representation similar to that documented for humans?
\item And for arithmetic problems: Do Pythia models show evidence in their latent representations of arithmetic facts of the memory fact network documented for humans?
\end{enumerate}

\section{Method}


\subsection{Models: Pythia Family}

We used Pythia models trained on the 800GB Pile \citep{biderman2023pythia,gao2020pile} accessed through HuggingFace. These are GPT-2-like models that range in size from 70M to 12B parameters. We chose the 12 billion parameter model as it responded the best to instructions. (For the smaller model sizes, accuracy on basic arithmetic questions, even with few-shot prompting, degraded significantly.) Details on software versions and hardware configuration are given in Appendix~\ref{app:environment}.

\subsection{Materials: The Pile}

The deduplicated version of the Pile \citep{gao2020pile} was accessed through HuggingFace via \texttt{EleutherAI/the\_pile\_deduplicated}. This was chosen because it is the same dataset that the deduped versions of the Pythia models were trained on.


We extracted every integer using a regular expression that allowed an optional leading sign and thousands-separators, but excluded integers embedded in larger tokens and fractional parts of decimals. We found 4.78 billion integers and tabulated the frequencies of integers from 1--100 for our analysis.

To obtain the distribution of arithmetic problems, we scanned each document in the Pile with a regular expression designed to capture arithmetic statements of the form \prob{a}{b}{c}, where the two operands and the stated result were integers, with an optional leading sign and optional comma thousands-separators, joined by one of $+$, $-$, $\times$, or $\div$ (as well as \texttt{-}, \texttt{*}, \texttt{/}). Each candidate expression was then verified by computing $a \mathbin{\op} b$ and comparing the result to the stated value of $c$. Candidates whose computed value matched were recorded as verified equations, yielding 204{,}073 verified expressions.


\subsection{Measures: Surprisal}

We use surprisal, the negative log-probability the model assigns to the correct answer, as a measure of how easy the model found a particular problem. Surprisal captures how expected a correct completion is given the model's learned distribution. Thus, a problem the model finds easy will have a lower surprisal, as the correct token is assigned high probability, while a problem it finds difficult will have a higher surprisal. Surprisal is assumed to be an analog of human reaction time \citep{hale-2001-probabilistic, levy2008expectation}. For arithmetic problems \prob{a}{b}{c}, we calculate the surprisal on the integer token $c$. For subtraction problems where there may be a negative sign (\texttt{-}) which is a separate token from the magnitude token, we calculate the sum of the surprisal of the negative sign token and the integer.

\section{Results}

\subsection{Frequency of numbers in the Pile}

\begin{figure}
  \centering
  \includegraphics[width=0.8\linewidth]{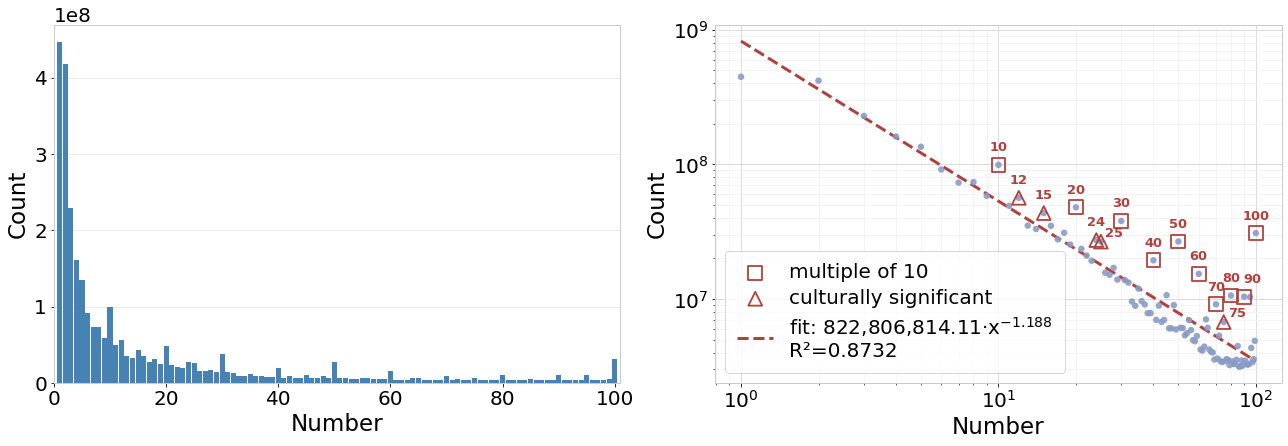}
  \caption{Distribution of numbers 1 to 100 in the Pile. (left) Count of each number. (right) Log-log plot of the count data.
  }
  \label{fig:number-freq}
\end{figure}

The first research question asks whether the frequency of numbers in the Pile is a power function of their size, with culturally significant numbers being exceptions to this general trend. We focused on the range 1--100, matching classic cognitive science studies. As Figure~\ref{fig:number-freq} shows, the numbers do indeed follow a power function ($R^2 = 0.87$, $p < 0.001$). For culturally significant numbers, there are the expected frequency spikes at multiples of 10 (reflecting our base-10 number system), 5 and 25 (for currency), and idiosyncratic numbers like 12 (e.g., ``dozen''). These exceptions are more clearly visible in the log-log plot.

\subsection{Frequency of arithmetic problems in the Pile}

\begin{figure}
  \centering
  \includegraphics[width=0.9\linewidth]{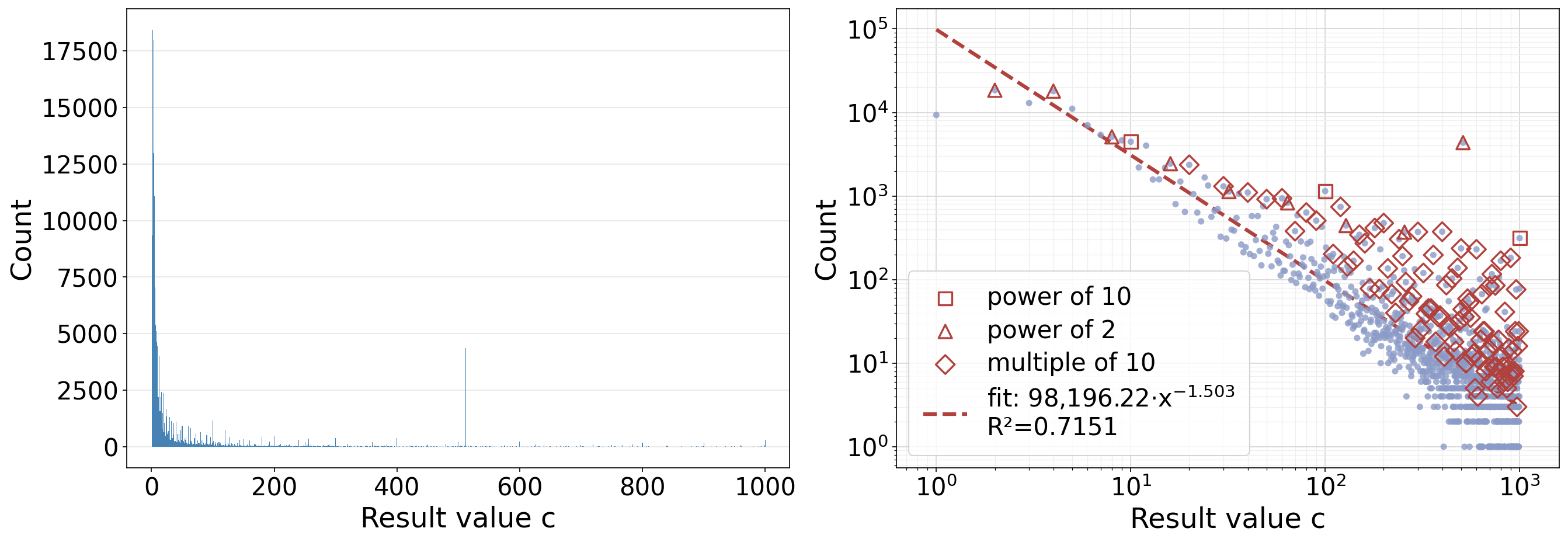}
  \caption{(left) Frequency of arithmetic expressions by result value (for $c \le 1000$). (right) Log-log plot of the same data.
  }
  \label{fig:arith-freq}
\end{figure}

The second research question asks whether the distribution of arithmetic problems in the Pile also follows a power function of their size, and if exceptions can be explained by their role in algorithms for multidigit arithmetic (i.e., powers of 10 and their multiples).
Figure~\ref{fig:arith-freq} plots the frequency of problems by the size of their result $c$. A power function provides a good account of the data ($R^2 = 0.72$, $p < 0.001$).
(This is also true for each of the four operations; see Appendix~\ref{app:arithmetic-operation}.)
With respect to the exceptions, there are the predicted frequency spikes at powers of 10 and their multiples.
Surprisingly, there are also frequency spikes at powers of 2. We conjecture that these are not cognitively meaningful (i.e., that people do not also find these numbers significant) but rather reflect a bias of the Pile towards computer-specific discourse (e.g., that $2^8 = 256$); we return to this point in the Discussion.

\subsection{LLM random number generation reflects the pretraining distribution}

The third research question moves from the statistical structure of the symbolic environment to the question of the performance of LLMs trained in this environment. Specifically, do these models perform as humans do on the number production task, generating numbers according to a power function with exceptions for culturally significant numbers?

We focus on the largest model, Pythia-12B-deduped. The model was prompted with the same instructions that human participants receive: \texttt{"Question: Generate a list of random numbers between 1 and 100.\textbackslash nAnswer:"}. The model performed the task 1000 times, simulating 1000 experimental participants. The parameter settings were temperature $= 1.0$ with both top-$k$ and top-$p$ disabled; sampling was unrestricted. We did not specify the exact length of the list to avoid biasing the model towards generating that number. Each prompt returned a mean of 9.5 numbers.

\begin{figure}
  \centering
  \includegraphics[width=\linewidth]{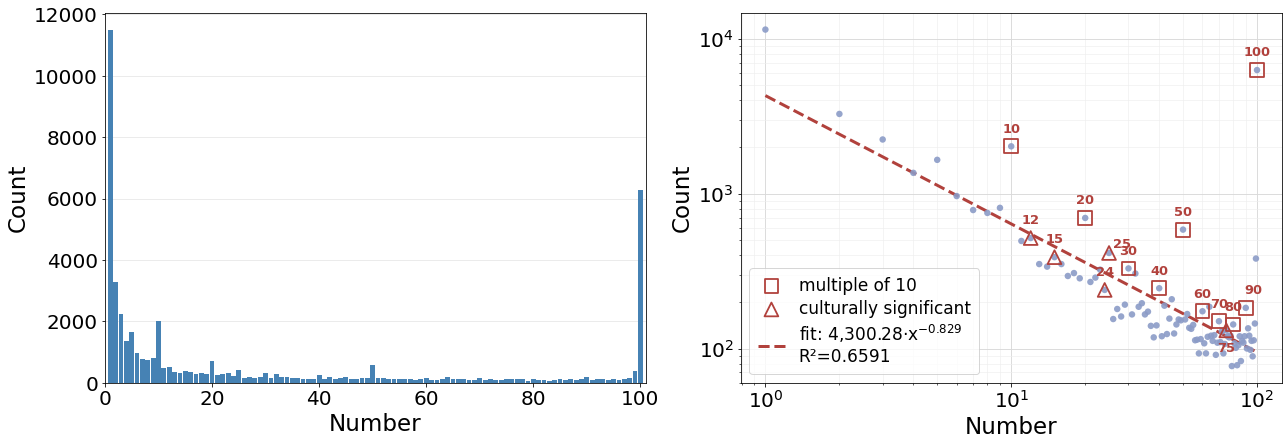}
  \caption{Number production task results for Pythia-12B-deduped. (left)
  Frequency with which each number was produced across 1000 runs. (right) Log-log plot of the frequency data.
  }
  \label{fig:number-production}
\end{figure}

As Figure~\ref{fig:number-production} shows, the distribution of numbers produced follows a power function ($R^2 = 0.66$, $p < 0.001$). That the overall fit is lower than in previous analyses can be explained by the nature of the prompt: because it contains 1 and 100, the model is biased to produce these numbers much more frequently. This can be shown by removing them and fitting a power function to the frequencies of 2--99; the fit improves substantially ($R^2 = 0.812$, $p < 0.001$). Turning to the culturally significant numbers, consider the log-log plot of the results. There are the expected spikes at 10 and multiples of 10, consistent with our base-10 number system. This follows from the overrepresentation of these numbers in the Pile, the symbolic environment in which the model was trained, and matches the exceptional nature of these numbers for humans. Interestingly, the other culturally significant numbers (multiples of 5, especially 15, and 12) were not more frequently produced by the model than predicted by the power law
(with the exception of 25).

\subsection{Two-digit arithmetic displays the problem size effect}
\label{sec:twodigit}

The fourth research question asks whether the distribution of arithmetic problems in the symbolic environment shapes the performance of LLMs trained in this environment: are they more accurate on problems that occur more frequently in the corpus, consistent with the data from textbook studies?

We again focused on Pythia-12B-deduped; see Appendix~\ref{app:smaller-models-twodigit} for the results for the smaller models. The model was prompted with each arithmetic problem in the $100 \times 100$ table (all combinations of 1–100) for each of the four operations, e.g., “7 + 5 =”. 

\begin{figure}
  \centering
  \includegraphics[width=0.85\linewidth]{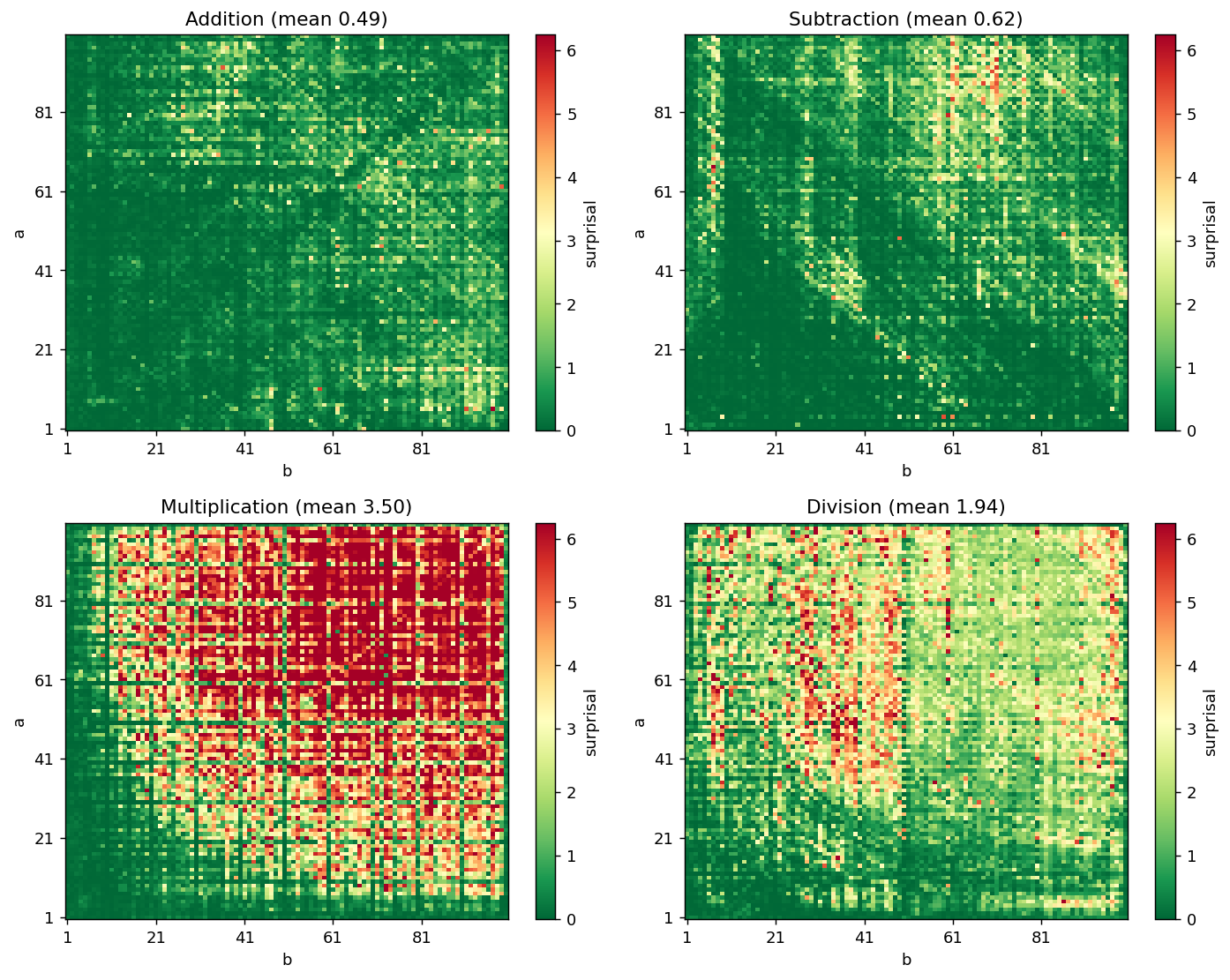}
  \caption{4-shot surprisal across one- and two-digit arithmetic problems. 
}
  \label{fig:surprisal-2d}
\end{figure}

The model achieved differing accuracies for each operation: addition (86.1\%), subtraction (80.6\%), multiplication (38.2\%), and division (37.1\%). The more sensitive measure was surprisal; see Figure~\ref{fig:surprisal-2d}. For example, for addition, surprisal values ranged between 0.003 and 6.316. As predicted, these values generally behaved in concordance with the problem size effect, with larger surprisal values for larger problems. This is shown quantitatively in the correlation between surprisal and problem size ($c$) for each operation: addition ($r = 0.316$, $p < 0.001$), subtraction ($r = 0.373$, $p < 0.001$), multiplication ($r = 0.605$, $p < 0.001$), and division ($r = 0.440$, $p < 0.001$). Thus, the model shows the problem size effect observed in humans in its performance. We also evaluated whether surprisal on a problem was negatively correlated with the frequency of that problem in the Pile. This was the case: addition ($r = -0.033$, $p < 0.001$), subtraction ($r = -0.052$, $p < 0.001$), multiplication ($r = -0.148$, $p < 0.001$), and division ($r = -0.131$, $p < 0.001$). Taken together, these findings are consistent with the proposal that the problem size effect arises because of the distribution of problems in the cognitive environment.

\subsection{Latent number representations form a compressed number line}
\label{sec:mds}

The performance of the Pythia-12B-deduped model leaves open the question of the underlying representations. Following the approach of \cite{shah2023numeric}, we asked whether the number representations that Pythia learns are organized as a compressed number line, as they are in humans. For each layer of the model, we read out vector representations for the numbers 1–100, built a 100 × 100 cosine similarity matrix, submitted this to classical (Torgerson) MDS, and requested a one-dimensional solution with the number 1 anchored at the left. We then fit a power function ($pos = a n^b + c$) predicting a number's MDS position $pos$ from its size $n$.

\begin{figure}
  \centering
  \begin{subfigure}{0.48\linewidth}
    \includegraphics[width=\linewidth]{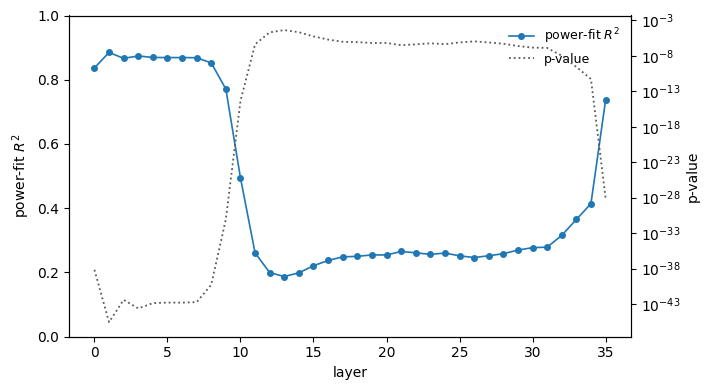}
    \phantomsubcaption{}
    \label{fig:mds-r2}
  \end{subfigure}\hfill
  \\[1ex]
  \begin{subfigure}{\linewidth}
    \centering
    \includegraphics[width=\linewidth]{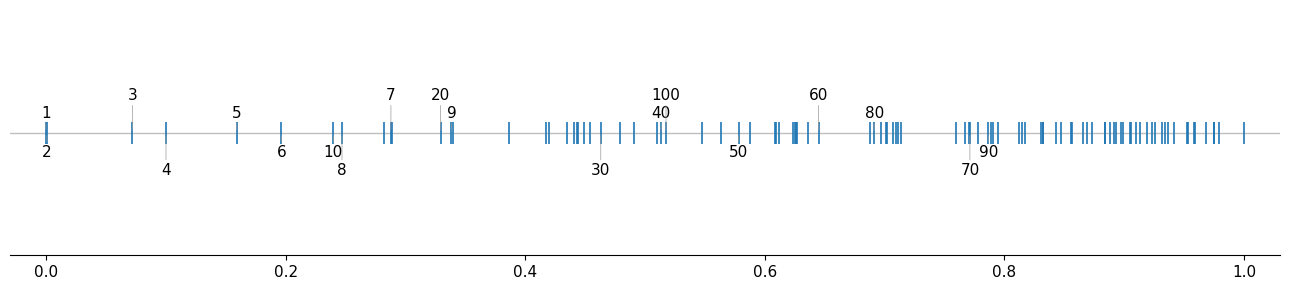}
    \phantomsubcaption{}
    \label{fig:mds-line}
  \end{subfigure}
  \caption{(a) Power-function fit ($R^2$) of one-dimensional MDS position to number value for each layer of Pythia-12B-deduped (0 = embeddings). (b)
  The recovered number line, pooled across layers.
  }
  \label{fig:mds}
\end{figure}

The power function fit is strongest in the earlier layers (peak $R^2 = 0.885$ at layer 1) and in the final layer, with a pronounced drop through the middle layers of the network ($R^2 \approx 0.19$--$0.30$ over layers $\sim 12$--$30$; see Figure~\ref{fig:mds-r2}). A layer-averaged solution (following Shah et al.'s method of averaging the similarity matrices across layers before applying MDS) gives an overall fit of $R^2 = 0.892$.

The MDS-reconstructed number line is clearly compressed, with larger numbers closer together than smaller numbers; see Figure~\ref{fig:mds-line}. An interesting observation is the position of the number 100.
Its central location achieves minimal average distance to all other numbers; this might be due to its cultural significance, being both a power of 10 and a currency denomination. Overall, in learning about numbers from the Pile, Pythia-12B-deduped acquires a human-like and compressed number line representation, most clearly in the earliest layers.

\subsection{Latent arithmetic representations explain the problem size effect}
\label{sec:latent-arith}

We next asked whether the latent arithmetic representation for each of the four operations has structure consistent with the problem size effect. The class memory network account of arithmetic fact retrieval represents a problem \prob{a}{b}{c} as the nodes for $a$ and $b$ connected in a grid topology, with the strength of the association to the node for $c$ decreasing as problem size grows \citep{ashcraft1992}.

\begin{figure}
  \centering
  \includegraphics[width=\linewidth]{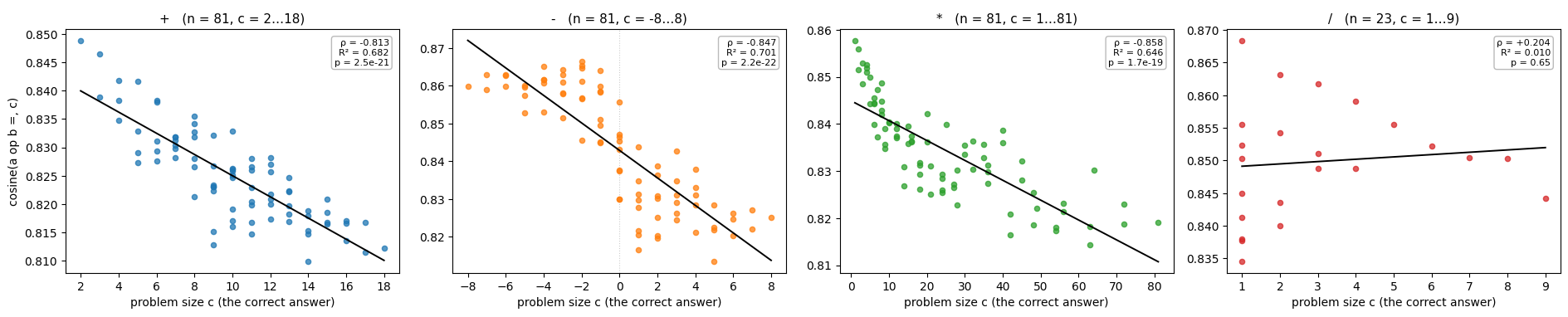}
  \caption{
  Cosine similarity of ``$a \mathbin{\op} b =$'' and the correct answer $c$ at layer 3, for each operation.
  }
  \label{fig:probsize-layer3}
\end{figure}

To test for an analogous structure in LLMs, for each operation and for each layer, we presented Pythia-12B-deduped with $a \mathbin{\op} b$, read out the vector representation from the residual stream, did the same for $c$, computed the cosine similarity between the generated and correct answer vectors, and plotted that similarity as a function of problem size $c$. The prediction was that the problem size effect would manifest with a negative correlation: as the problem size $c$ increases, the similarity between latent representations for $a \mathbin{\op} b$ and $c$ would decrease. This was largely the case. For the addition, subtraction, and multiplication (but not division) operations, for most layers, the predicted negative correlation obtained. See Appendix~\ref{app:probsize-fit-layer} for a depiction of the layer-wise correlations. Figure~\ref{fig:probsize-layer3} shows this for layer 3, which is representative. Except for division, the latent representations of the model capture the problem size effect, effectively simulating the class memory fact network account.

\section{Discussion}

Mathematical cognition theories differ on whether number and arithmetic concepts have been built into the brain by evolution because of their adaptive value \citep{spelke2007} or whether they are largely learned through experience in the symbolic environment and thus reflect its statistical structure \citep{piantadosi2012}.
Cognitive scientists have partially evaluated the second, learning proposal using small corpora \citep{dehaene1992crosslinguistic,pajot2025} and textbook studies \citep{hamann1986}. Here, we used NLP resources and models: the Pile \citep{gao2020pile} and Pythia models trained on this corpus \citep{biderman2023pythia}. This enabled a more comprehensive and stronger test of the learning proposal: the Pile is a better proxy for the symbolic learning environment, and evaluating Pythia models trained on the Pile supports more direct evaluations of whether learned representations reflect the statistical structure of the symbolic environment.


We found that the frequency of numbers follows a power function, with exceptions for culturally significant numbers---powers of 10 and their multiples, numbers important for time (e.g., 15) and currency (e.g., 25), and idiosyncratic numbers (e.g., 12)---which occur more frequently than predicted. This corroborates findings from cognitive science studies \citep{dehaene1992crosslinguistic,pajot2025,pollmann1996}. The frequency of arithmetic problems also decreases as a power function of their size (i.e., their result $c$) \citep{ashcraft1992,zbrodoff2005}.
We then evaluated whether the distribution of numbers in the symbolic environment matters for performance. This was the case: Pythia-12B-deduped produces numbers according to a power function, with culturally significant numbers produced more frequently, matching human performance \citep{noma1975}. It is also more correct on arithmetic problems that occur more frequently in the Pile, solidifying the problem size effect documented in textbook studies \citep{hamann1986}. Finally, we examined the latent representations of the model, finding that numbers showed the same compressed number line structure documented for humans \citep{stevens1957} and arithmetic problems the same memory fact network topology \citep{ashcraft1992}.



\subsection{Limitations}

The current study revealed some limits on using the Pile as a proxy for the symbolic environment. Language as captured in text is only a subset of the symbolic environment, and a biased one at that, as it also reflects the biases of the larger culture. For example, on the number production task, Pythia produces 99 more frequently than predicted by a power function; see Figure~\ref{fig:number-production}. However, this is not the case for humans \citep{noma1975}. The model's behavior likely derives from the use of ``99'' in pricing \citep{schindler1997}, a cultural convention that leads to its overrepresentation in the electronic texts that make up the Pile -- but not increased prominence in human number representations.
Conversely, whereas 99
and powers of 2 are 
overrepresented, other numbers are underrepresented in the Pile and in Pythia generations relative to human performance. For example, on the number production task, people produce culturally significant numbers relevant for telling time (e.g., 15), for naming currency denominations (e.g., 5 and 25), and that have archaic origins (e.g., 12) more often than predicted by a power function \citep{noma1975}. However, this was not true of Pythia's generations on this task; see Figure~\ref{fig:number-production}. This signals a limit in using the Pile, a collection of electronic texts, as a proxy for the symbolic environment.


\subsection{Future directions}

The Pile's power-function distribution of numbers and arithmetic problems was reflected in both the performance and the latent representations of Pythia-12B-deduped, which we take as 'more direct' evidence that the symbolic environment shapes mathematical representations.

A stronger, 'more causal' demonstration would entail manipulating the symbolic environment and evaluating if a model trained in a modified environment reflects its statistical structure. For example, if the Pile was edited such that numbers are equiprobable rather than following a power function, would a model trained in this uniform environment, when performing the number production task, generate numbers with equal frequency? If so, this would show strong alignment between the statistical structure of the symbolic environment and the organization of mental representations predicted by the learning hypothesis. However, if the model continues to generate numbers according to a power function, then this would challenge the learning proposal in its naive form and prompt the search for other properties of corpora or inductive biases of models that continue to support the power function.


\begin{ack}
No acknowledgements.
\end{ack}

{
\small
\bibliographystyle{plainnat}
\bibliography{references}
}

\clearpage


\appendix

\section{Experimental environment and code}
\label{app:environment}

Code to reproduce the analyses on the Pile and Pythia is available at \url{https://github.com/wristy/corpus-study}).

\begin{table}[h]
  \caption{Software versions, model settings, and hardware.}
  \label{tab:environment}
  \centering
  \begin{tabular}{ll}
    \toprule
    \multicolumn{2}{l}{\textbf{Software versions}} \\
    \midrule
    \texttt{python}             & 3.9.12 \\
    \texttt{torch}              & 2.7.0+cu126 \\
    \texttt{torch\_cuda\_build} & 12.6 \\
    \texttt{cudnn}              & 90501 \\
    \texttt{transformers}       & 4.52.4 \\
    \texttt{accelerate}         & 1.10.1 \\
    \texttt{huggingface\_hub}   & 0.36.2 \\
    \texttt{numpy}              & 1.21.5 \\
    \texttt{pandas}             & 1.4.2 \\
    \texttt{matplotlib}         & 3.5.1 \\
    \midrule
    \multicolumn{2}{l}{\textbf{Model settings}} \\
    \midrule
    model    & \texttt{EleutherAI/pythia-12b-deduped} \\
    revision & \texttt{step143000} \\
    dtype    & \texttt{torch.float16} \\
    \midrule
    \multicolumn{2}{l}{\textbf{Hardware}} \\
    \midrule
    GPU        & NVIDIA H200 \\
    GPU memory & 150.1 GB \\
    GPU count  & 1 \\
    \bottomrule
  \end{tabular}
\end{table}
\FloatBarrier

\section{Frequency of arithmetic problems by operation}
\label{app:arithmetic-operation}

\begin{figure}[!htb]
  \centering
  \includegraphics[width=0.9\linewidth]{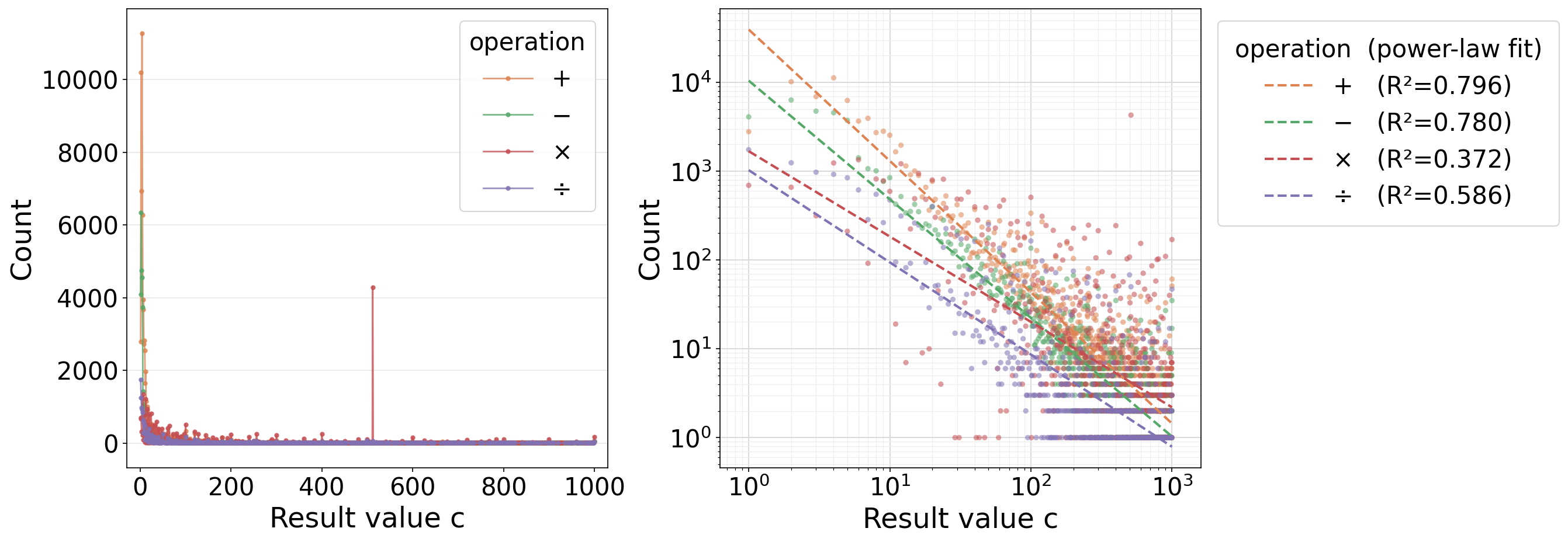}
  \caption{(left) Frequency of arithmetic expressions by result value (for
  $c \le 1000$), plotted separately for each arithmetic operation. (right)
  Log-log plot of the same data. The corpus reproduces the operation effect:
  addition is more frequent than multiplication, which is more frequent than
  division.}
  \label{fig:arith-freq-op}
\end{figure}

We further note that the results are consistent with the operation effect, the finding that some operations are easier than others \citep{campbell2001}. Specifically, addition is easier than multiplication, which is easier than division. As Figure~\ref{fig:arith-freq-op} shows, the Pile mirrors this finding, with addition problems more frequent than multiplication problems, which are more frequent than division problems. This ordering holds for problems where $c < 100$, which represent the `table facts'.
\clearpage

\section{Frequency by digit count}
\label{app:digitcount}

\begin{figure}[!htb]
  \centering
  \begin{subfigure}{0.48\linewidth}
    \includegraphics[width=\linewidth]{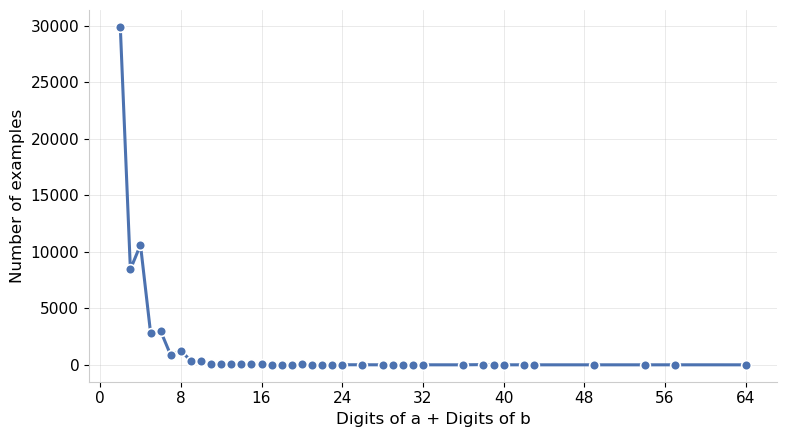}
    \caption{}
  \end{subfigure}\hfill
  \begin{subfigure}{0.48\linewidth}
    \includegraphics[width=\linewidth]{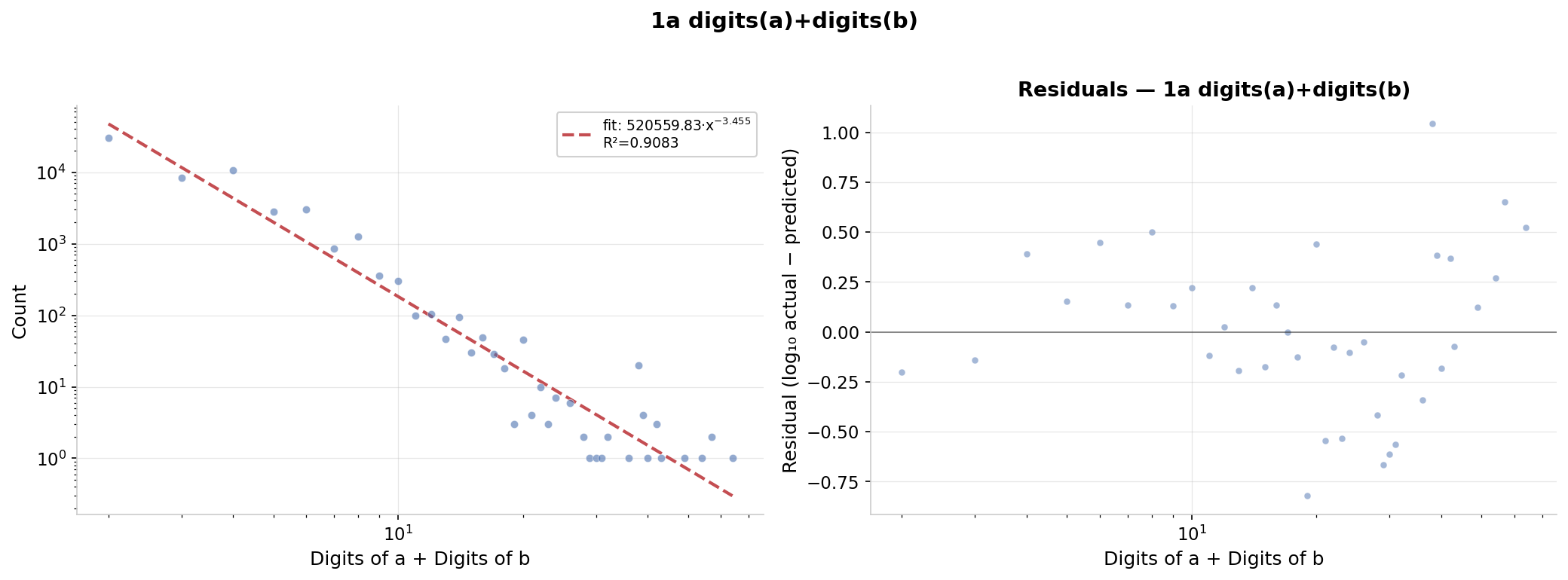}
    \caption{}
  \end{subfigure}
  \\[1ex]
  \begin{subfigure}{0.48\linewidth}
    \includegraphics[width=\linewidth]{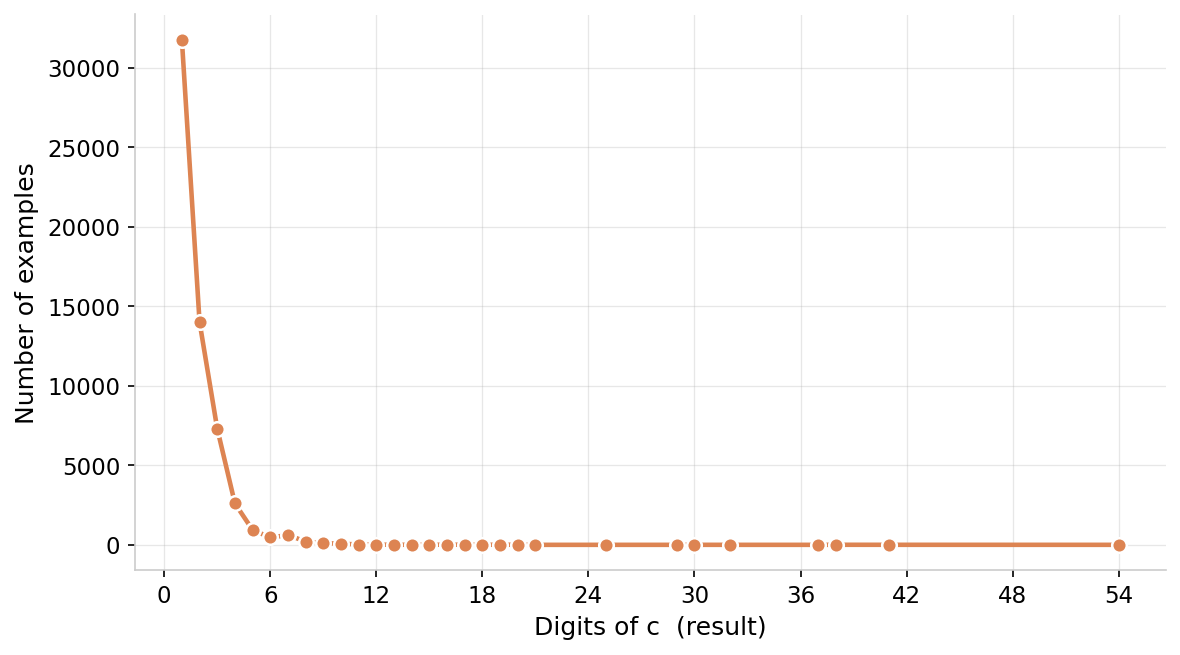}
    \caption{}
  \end{subfigure}\hfill
  \begin{subfigure}{0.48\linewidth}
    \includegraphics[width=\linewidth]{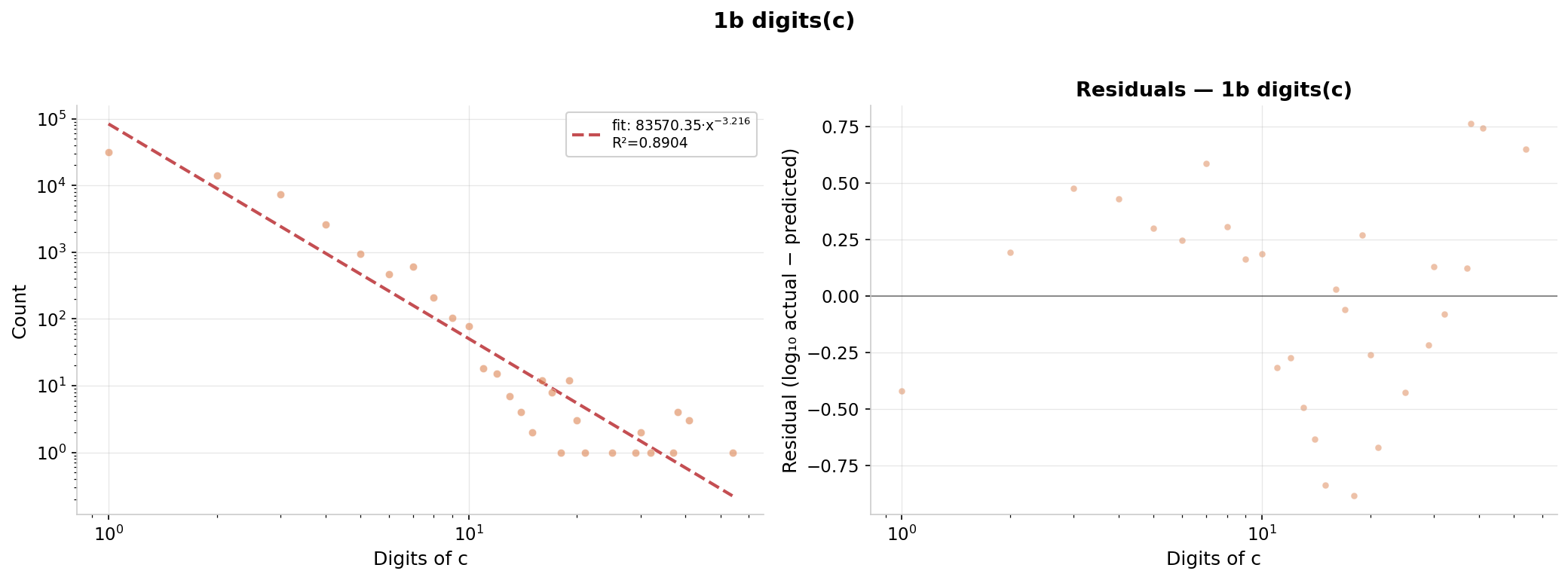}
    \caption{}
  \end{subfigure}
  \caption{Frequency of verified expressions by operand digit counts (a, b) and
  by result digit counts (c, d). Left: raw frequencies. Right: power-law fit of
  counts.}
  \label{fig:digitcount}
\end{figure}

\section{Zero-shot accuracy and surprisal}
\label{app:zeroshot}

Compared to four-shot accuracy, zero-shot accuracy is dramatically lower, at 2.0\% overall. Surprisal nonetheless shows a clear pattern in which smaller-magnitude problems have lower surprisal than larger-magnitude problems, indicating alignment with the magnitude effect observed in humans.

\begin{figure}[h]
  \centering
  \includegraphics[width=0.9\linewidth]{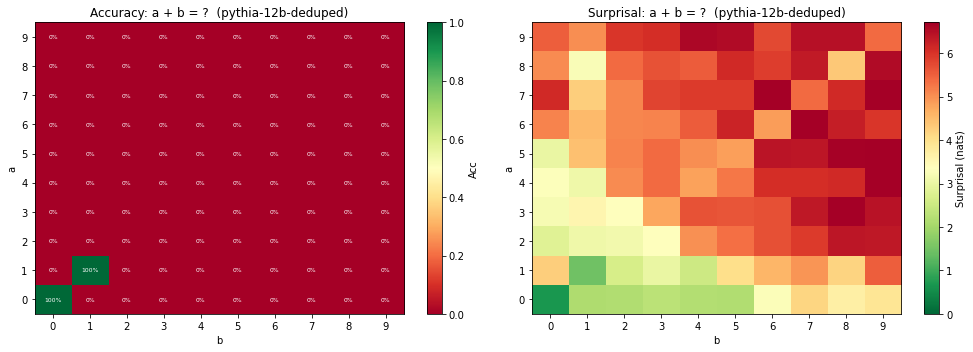}
  \caption{Zero-shot accuracy and surprisal across 100 single-digit addition
  problems, Pythia-12B-deduped.}
  \label{fig:zeroshot}
\end{figure}

\section{Single-digit arithmetic shows no problem size effect}
\label{app:singledigit}

\subsection{Single-digit arithmetic performance: no problem size effect}


Model accuracy was at ceiling for addition, multiplication, and division (100\%), with subtraction the exception (78\%); this is perhaps because 45 out of the 100 equations have negative answers. The more sensitive measure was surprisal. For example, for the $10 \times 10$ addition problems, surprisal values ranged between 0.002 and 0.368 ($M = 0.033$). However, these values did not behave in concordance with the problem size effect, where one expects larger surprisal values (signalling greater difficulty) for larger problems. In fact, the correlation between surprisal and problem size ($c$) was generally close to 0 and non-significant for each operation: addition ($r = 0.212$, $p = 0.034$), subtraction ($r = -0.183$, $p = 0.069$), multiplication ($r = -0.065$, $p = 0.52$), and division ($r = 0.146$, $p = 0.468$). Finally, correlations between surprisal and corpus frequency were likewise small and mostly non-significant: addition ($r = -0.113$, $p = 0.263$), subtraction ($r = -0.200$, $p = 0.046$), multiplication ($r = 0.062$, $p = 0.54$), and division ($r = -0.272$, $p = 0.17$). (For a visualization of the absence of a problem size effect for single-digit arithmetic problems, see Appendix~\ref{app:prob-size-single-dig-arith}.)

\FloatBarrier

\section{4-shot arithmetic on smaller models: 1- and 2-digit operands}
\label{app:smaller-models-twodigit}

What follows are results for smaller Pythia models on the same experiment as
Section~\ref{sec:twodigit}.

\newcommand{\smallmodeltabletwod}[3]{%
\begin{table}[!htb]
  \caption{#1}
  \label{#2}
  \centering
  \begin{tabular}{lrrrrrr}
    \toprule
    & \multicolumn{2}{c}{Accuracy}
    & \multicolumn{2}{c}{Surprisal--size}
    & \multicolumn{2}{c}{Surprisal--frequency} \\
    \cmidrule(lr){2-3}\cmidrule(lr){4-5}\cmidrule(lr){6-7}
    Operation & $M$ & $SD$ & $r$ & $p$ & $r$ & $p$ \\
    \midrule
    #3
    \bottomrule
  \end{tabular}
\end{table}}

\subsection{Pythia-70M-deduped}

\smallmodeltabletwod{Pythia-70M-deduped, 4-shot, operands $1$--$100$.}{tab:70minv}{%
    Addition       & 0.007 & 0.082 & $0.538$ & $<$1e-308 & $-0.006$ & 0.521    \\
    Subtraction    & 0.000 & 0.000 & $0.751$ & $<$1e-308 & $-0.108$ & 4.27e-27 \\
    Multiplication & 0.000 & 0.010 & $0.644$ & $<$1e-308 & $-0.292$ & 3.5e-195 \\
    Division       & 0.011 & 0.103 & $0.484$ & $<$1e-308 & $-0.106$ & 2.97e-26 \\
}

\begin{figure}[!htb]
  \centering
  \includegraphics[width=0.85\linewidth]{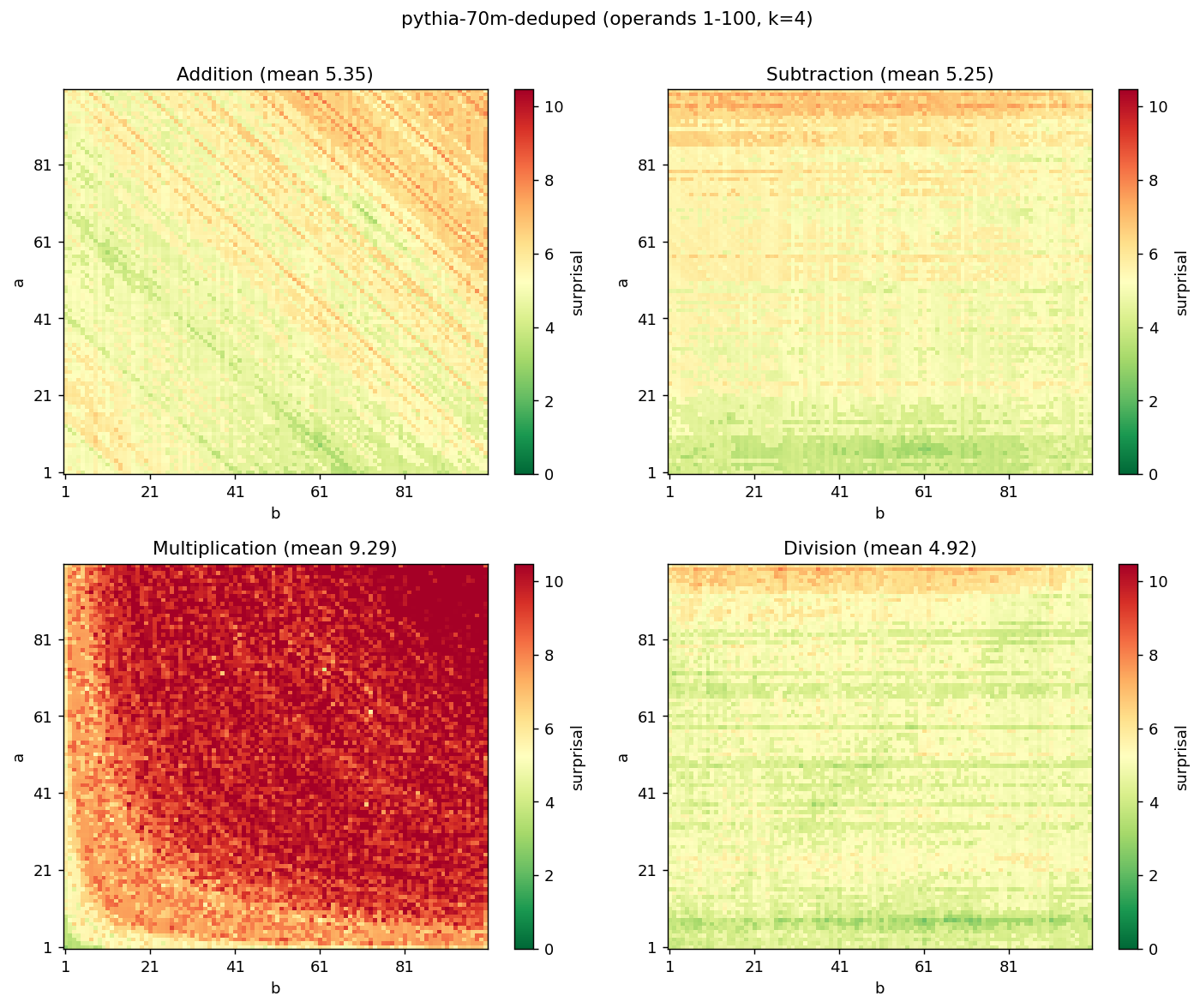}
  \caption{Pythia-70M-deduped, operands $1$--$100$, $k=4$.}
\end{figure}
\FloatBarrier
\clearpage

\subsection{Pythia-160M-deduped}

\smallmodeltabletwod{Pythia-160M-deduped, 4-shot, operands $1$--$100$.}{tab:160minv}{%
    Addition       & 0.008 & 0.091 & $0.251$ & 7.09e-144 & $ 0.011$ & 0.26      \\
    Subtraction    & 0.000 & 0.020 & $0.754$ & $<$1e-308 & $-0.125$ & 6.39e-36  \\
    Multiplication & 0.000 & 0.020 & $0.689$ & $<$1e-308 & $-0.306$ & 2.07e-216 \\
    Division       & 0.011 & 0.102 & $0.700$ & $<$1e-308 & $-0.171$ & 1.02e-66  \\
}

\begin{figure}[!htb]
  \centering
  \includegraphics[width=0.85\linewidth]{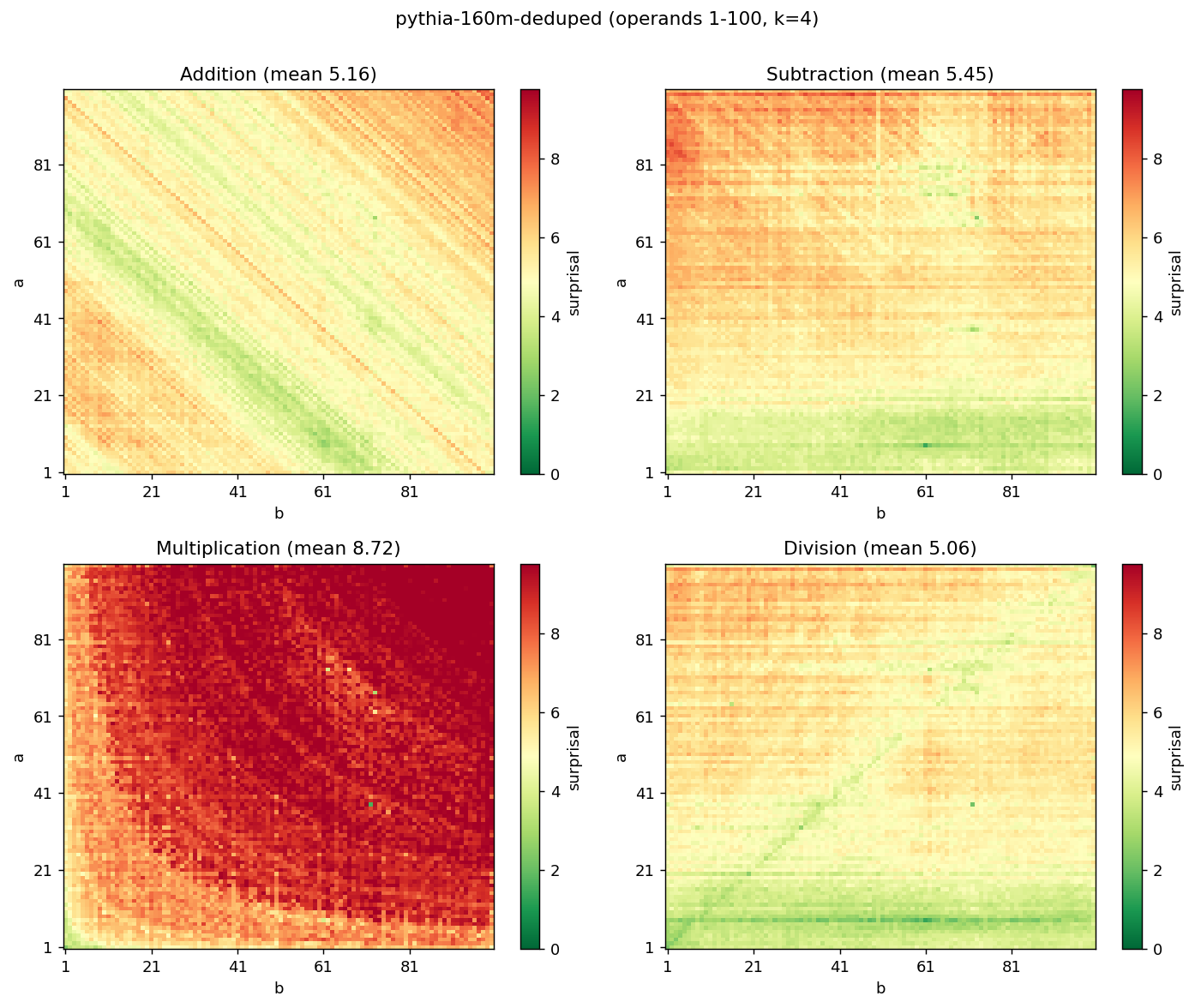}
  \caption{Pythia-160M-deduped, operands $1$--$100$, $k=4$.}
\end{figure}
\FloatBarrier
\clearpage

\subsection{Pythia-410M-deduped}

\smallmodeltabletwod{Pythia-410M-deduped, 4-shot, operands $1$--$100$.}{tab:410minv}{%
    Addition       & 0.001 & 0.022 & $0.694$ & $<$1e-308 & $-0.091$ & 4.88e-20  \\
    Subtraction    & 0.000 & 0.000 & $0.694$ & $<$1e-308 & $-0.208$ & 4.15e-98  \\
    Multiplication & 0.002 & 0.049 & $0.684$ & $<$1e-308 & $-0.325$ & 3.88e-245 \\
    Division       & 0.009 & 0.095 & $0.676$ & $<$1e-308 & $-0.202$ & 1.89e-92  \\
}

\begin{figure}[!htb]
  \centering
  \includegraphics[width=0.85\linewidth]{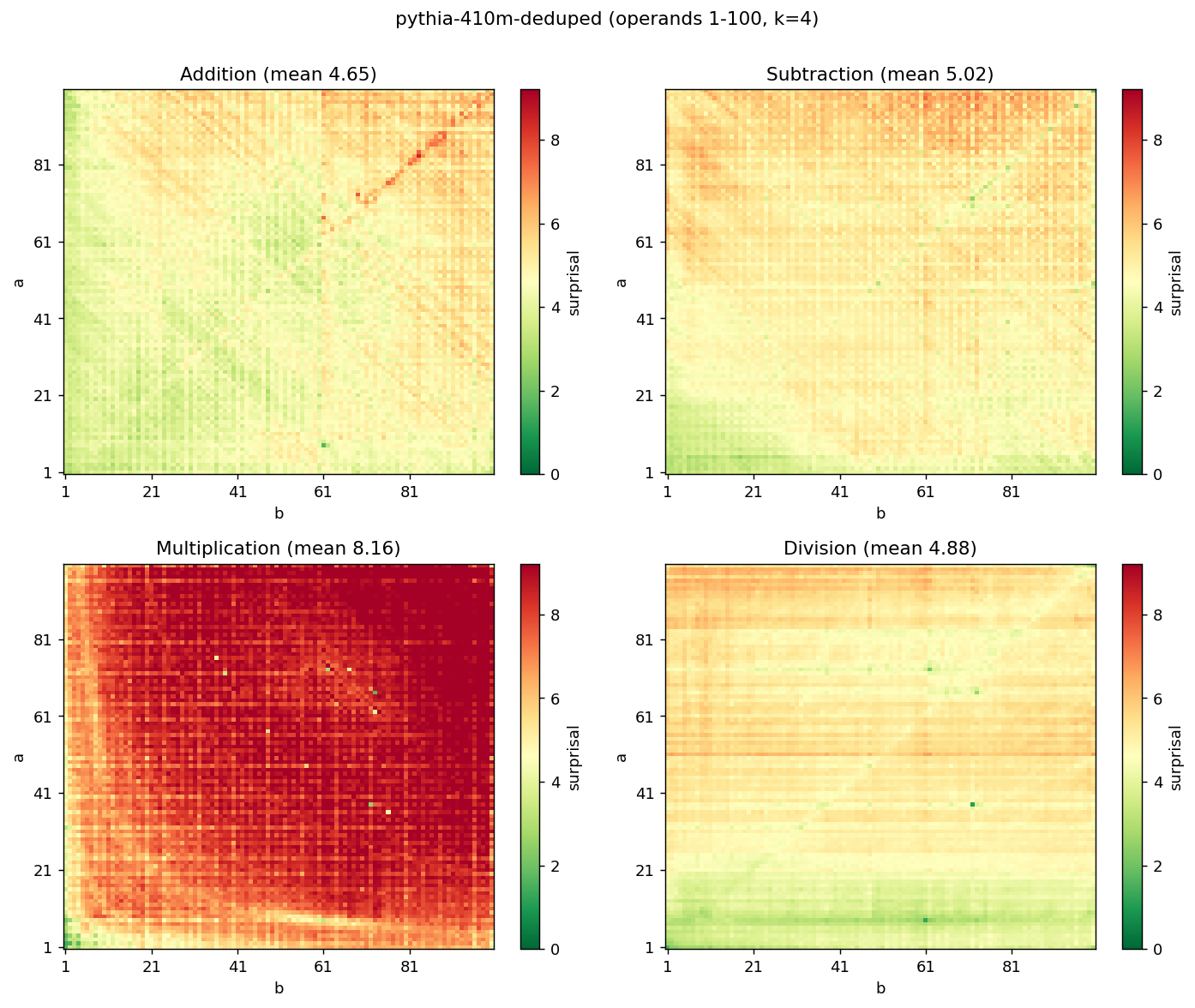}
  \caption{Pythia-410M-deduped, operands $1$--$100$, $k=4$.}
\end{figure}
\FloatBarrier
\clearpage

\subsection{Pythia-1B-deduped}

\smallmodeltabletwod{Pythia-1B-deduped, 4-shot, operands $1$--$100$.}{tab:1binv}{%
    Addition       & 0.082 & 0.275 & $0.671$ & $<$1e-308 & $-0.136$ & 1.27e-42  \\
    Subtraction    & 0.013 & 0.111 & $0.282$ & 8.09e-183 & $-0.202$ & 3.69e-92  \\
    Multiplication & 0.020 & 0.139 & $0.573$ & $<$1e-308 & $-0.305$ & 7.09e-214 \\
    Division       & 0.021 & 0.144 & $0.420$ & $<$1e-308 & $-0.225$ & 2.81e-115 \\
}

\begin{figure}[!htb]
  \centering
  \includegraphics[width=0.85\linewidth]{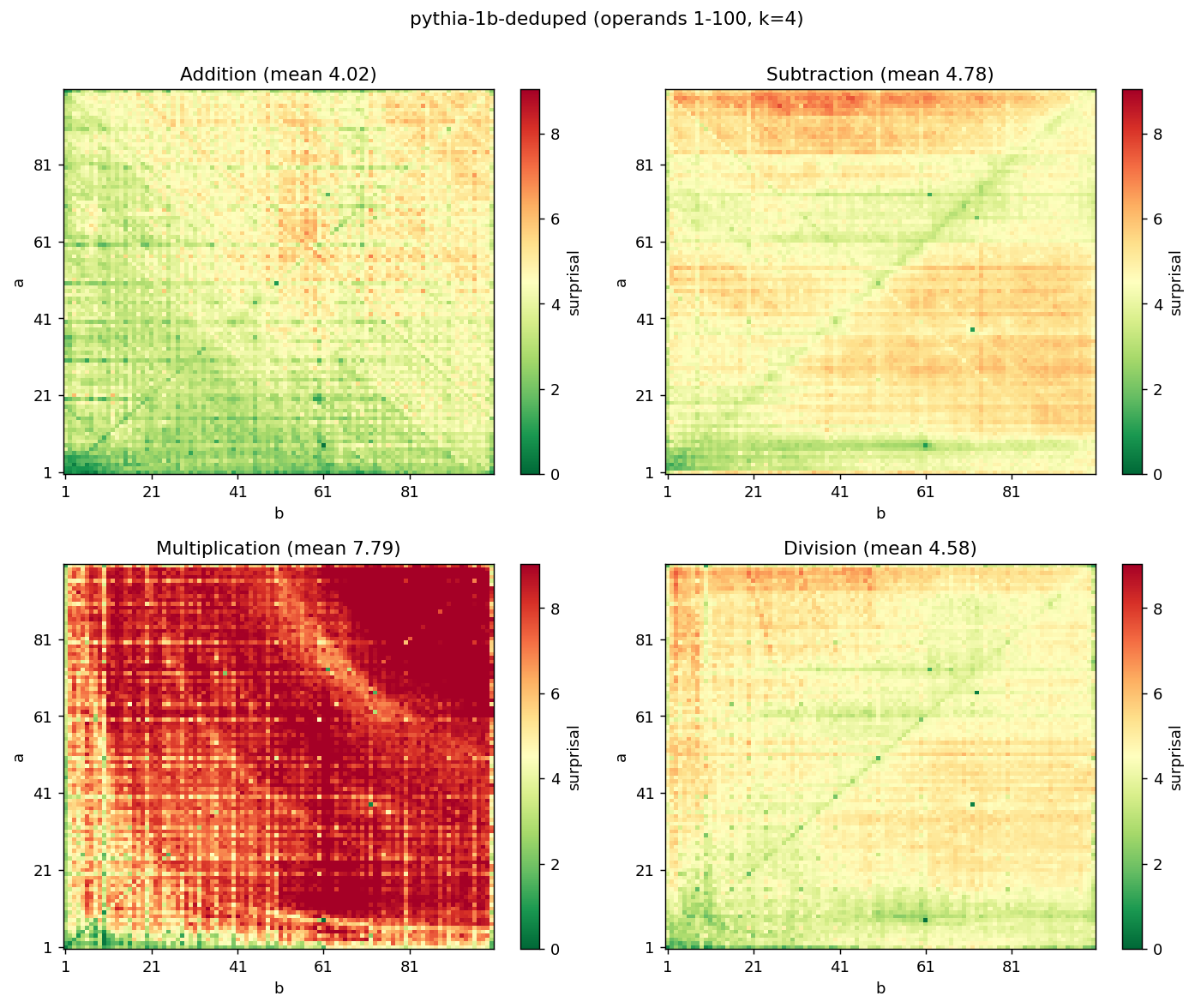}
  \caption{Pythia-1B-deduped, operands $1$--$100$, $k=4$.}
\end{figure}
\FloatBarrier
\clearpage

\subsection{Pythia-1.4B-deduped}

\smallmodeltabletwod{Pythia-1.4B-deduped, 4-shot, operands $1$--$100$.}{tab:14binv}{%
    Addition       & 0.283 & 0.451 & $0.624$ & $<$1e-308 & $-0.095$ & 1.76e-21  \\
    Subtraction    & 0.092 & 0.289 & $0.467$ & $<$1e-308 & $-0.210$ & 6.59e-100 \\
    Multiplication & 0.053 & 0.224 & $0.571$ & $<$1e-308 & $-0.241$ & 1.77e-132 \\
    Division       & 0.125 & 0.331 & $0.321$ & 2.14e-238 & $-0.181$ & 1.3e-74   \\
}

\begin{figure}[!htb]
  \centering
  \includegraphics[width=0.85\linewidth]{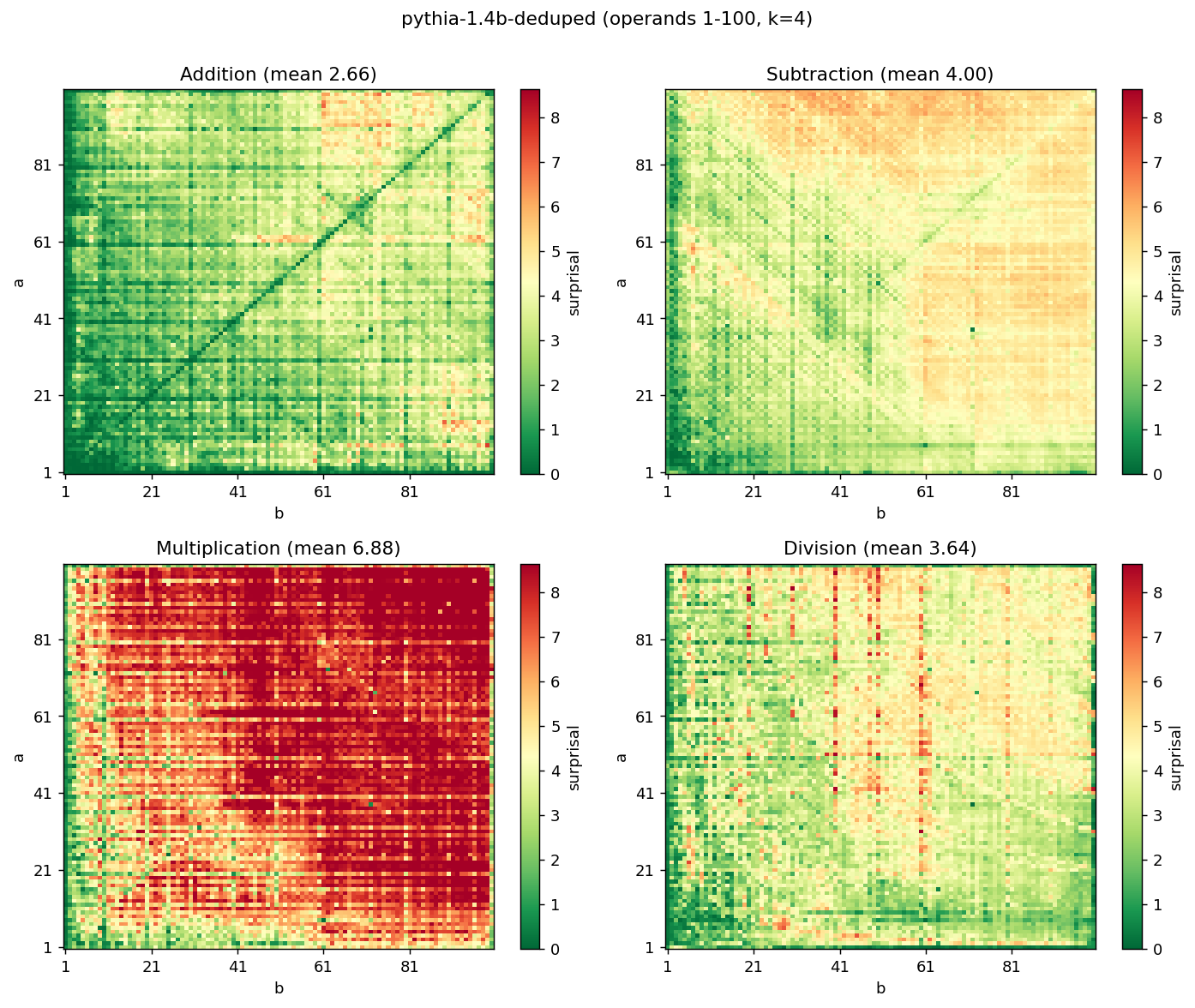}
  \caption{Pythia-1.4B-deduped, operands $1$--$100$, $k=4$.}
\end{figure}
\FloatBarrier
\clearpage

\subsection{Pythia-2.8B-deduped}

\smallmodeltabletwod{Pythia-2.8B-deduped, 4-shot, operands $1$--$100$.}{tab:28binv}{%
    Addition       & 0.912 & 0.284 & $0.320$ & 8.46e-237 & $-0.022$ & 0.0313   \\
    Subtraction    & 0.864 & 0.343 & $0.311$ & 2.51e-223 & $-0.045$ & 5.86e-06 \\
    Multiplication & 0.225 & 0.417 & $0.510$ & $<$1e-308 & $-0.193$ & 6.22e-85 \\
    Division       & 0.349 & 0.477 & $0.437$ & $<$1e-308 & $-0.169$ & 7.11e-65 \\
}

\begin{figure}[!htb]
  \centering
  \includegraphics[width=0.85\linewidth]{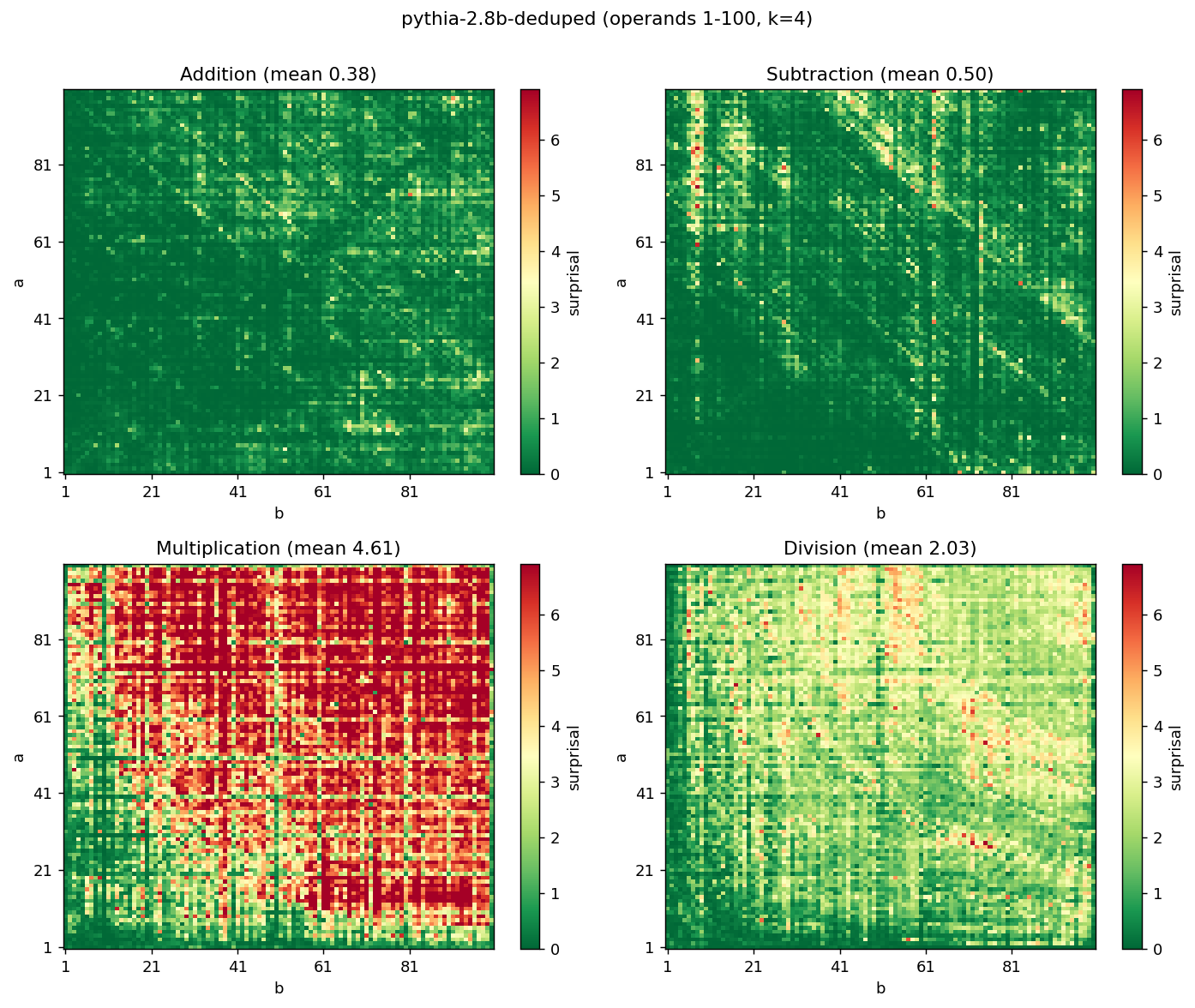}
  \caption{Pythia-2.8B-deduped, operands $1$--$100$, $k=4$.}
\end{figure}
\FloatBarrier
\clearpage

\subsection{Pythia-6.9B-deduped}

\smallmodeltabletwod{Pythia-6.9B-deduped, 4-shot, operands $1$--$100$.}{tab:69binv}{%
    Addition       & 0.706 & 0.456 & $0.156$ & 2.26e-55  & $-0.033$ & 0.000875 \\
    Subtraction    & 0.674 & 0.469 & $0.196$ & 4.61e-87  & $-0.045$ & 7.57e-06 \\
    Multiplication & 0.332 & 0.471 & $0.587$ & $<$1e-308 & $-0.144$ & 9.13e-48 \\
    Division       & 0.387 & 0.487 & $0.414$ & $<$1e-308 & $-0.134$ & 3.54e-41 \\
}

\begin{figure}[!htb]
  \centering
  \includegraphics[width=0.85\linewidth]{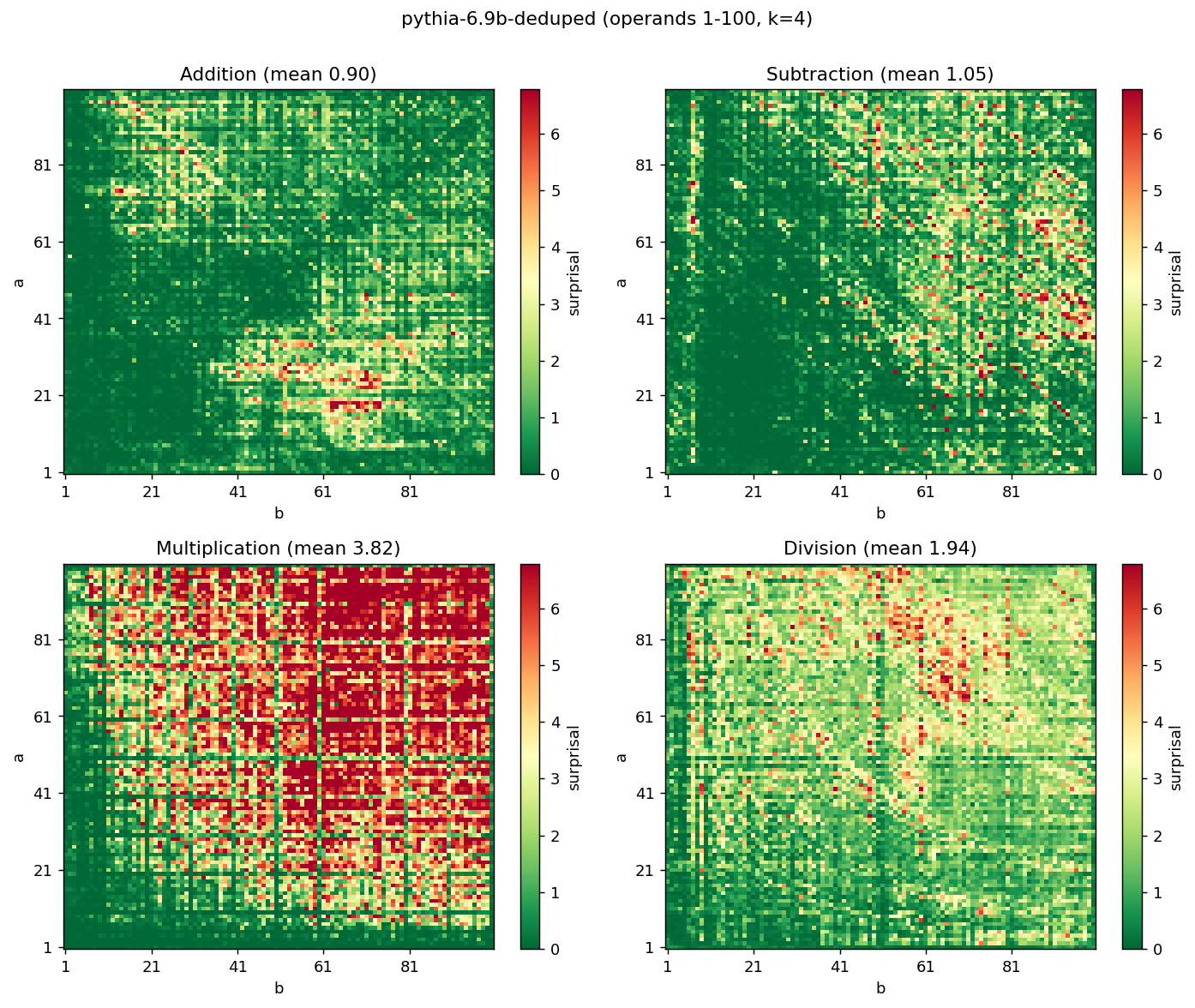}
  \caption{Pythia-6.9B-deduped, operands $1$--$100$, $k=4$.}
\end{figure}
\FloatBarrier

\section{4-shot arithmetic on Pythia-12B-deduped, single digit}
\label{app:prob-size-single-dig-arith}

What follows are results for the Pythia-12B-deduped model on the same experiment as Section~\ref{sec:twodigit}, including both heatmaps and the tables.

\begin{table}[!htp]
  \caption{Single-digit arithmetic task performance for all four operations (Pythia-12B-deduped, 4-shot, single-digit operands). Although model accuracy is high, there is no problem size effect: the correlations between surprisal and problem size ($|c|$) are generally non-significant. Nor is surprisal on a problem generally associated with frequency in the Pile.}
  \label{tab:singledigit}
  \centering
  \begin{tabular}{lrrrrrr}
    \toprule
    & \multicolumn{2}{c}{Accuracy}
    & \multicolumn{2}{c}{Surprisal--size}
    & \multicolumn{2}{c}{Surprisal--frequency} \\
    \cmidrule(lr){2-3}\cmidrule(lr){4-5}\cmidrule(lr){6-7}
    Operation & $M$ & $SD$ & $r$ & $p$ & $r$ & $p$ \\
    \midrule
    Addition       & 1.000 & 0.000 & $0.212$  & 0.0344 & $-0.113$ & 0.263  \\
    Subtraction    & 0.780 & 0.414 & $-0.183$ & 0.0686 & $-0.200$ & 0.0458 \\
    Multiplication & 1.000 & 0.000 & $-0.065$ & 0.52   & $0.062$  & 0.54   \\
    Division       & 1.000 & 0.000 & $0.146$  & 0.468  & $-0.272$ & 0.17   \\
    \bottomrule
  \end{tabular}
\end{table}

\begin{figure}[!htb]
  \centering
  \includegraphics[width=0.85\linewidth]{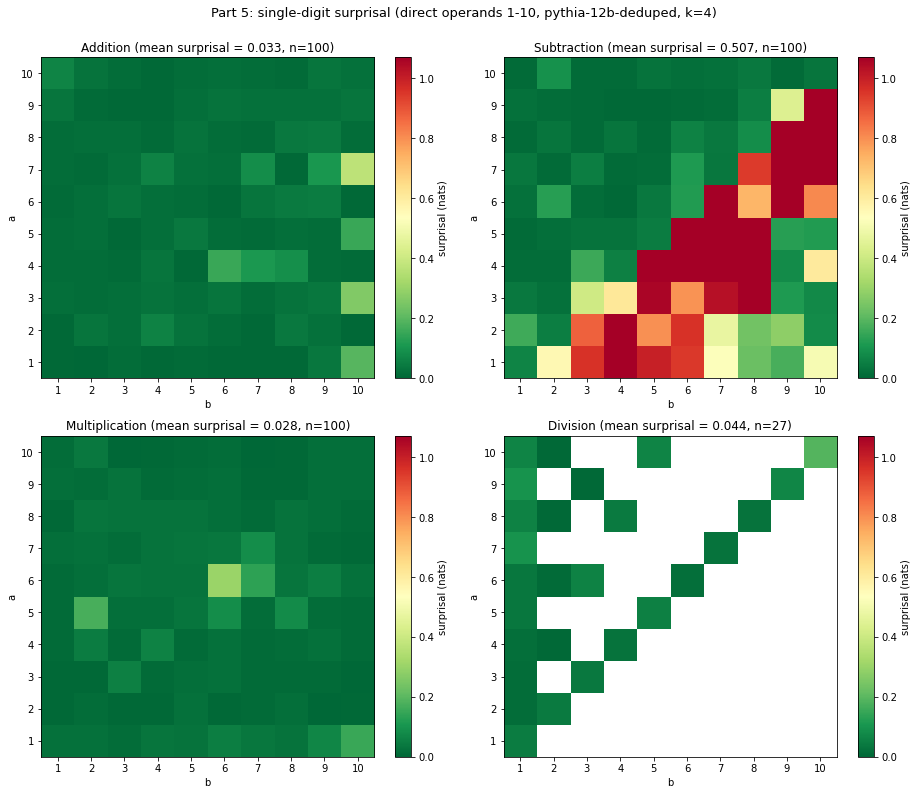}
  \caption{4-shot surprisal across 100 problems with $a, b \in [1,10]$.
  Surprisal is uniformly near floor except for some subtraction problems with
  negative results.}
  \label{fig:surprisal-1d}
\end{figure}
\FloatBarrier
\clearpage

\section{Layer-wise problem size effect}
\label{app:probsize-fit-layer}

\begin{figure}[!htp]
  \centering
  \includegraphics[width=0.9\linewidth]{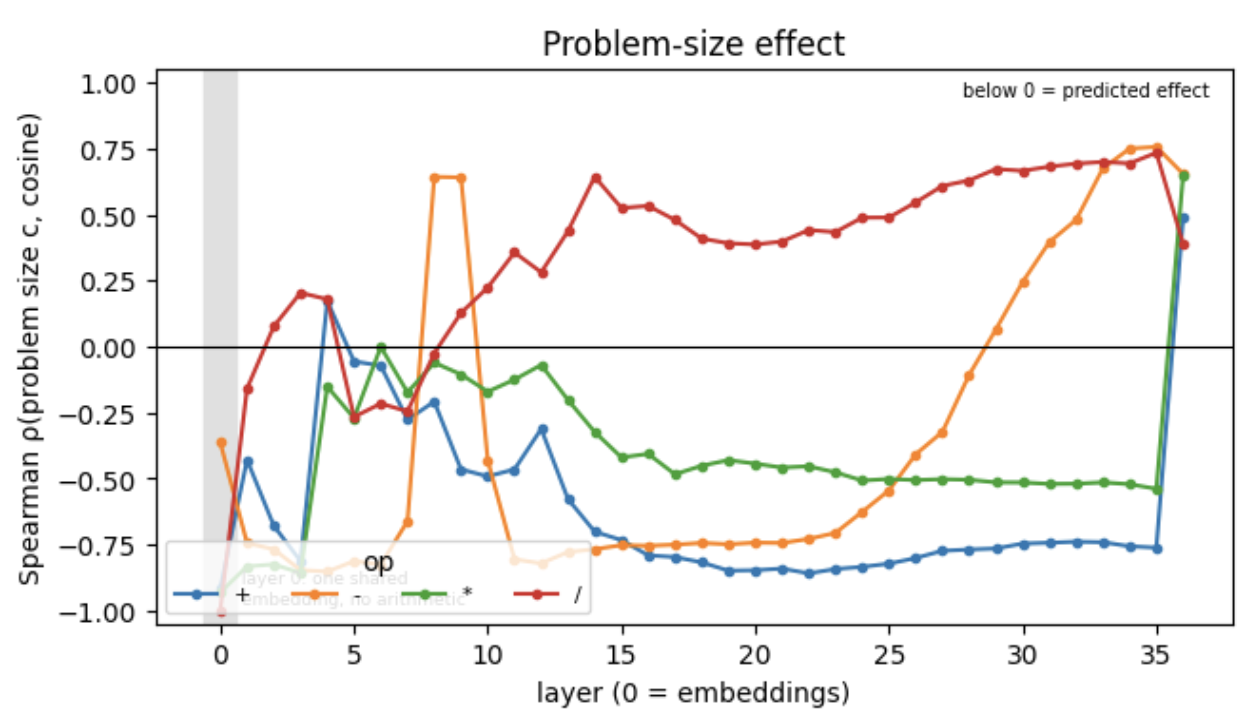}
  \caption{Spearman $\rho$ between problem size $c$ and the cosine
  similarity of ``$a \mathbin{\op} b =$'' to the correct answer, by layer and
  operation; values below 0 are the predicted effect.}
  \label{fig:probsize-layer}
\end{figure}


\newpage

\end{document}